\documentclass[11pt,a4paper]{article}

\usepackage[T1]{fontenc}
\usepackage[utf8]{inputenc}
\usepackage{lmodern}
\usepackage[margin=1in]{geometry}
\usepackage{amsmath,amssymb}
\usepackage{booktabs}
\usepackage{longtable}
\usepackage{array}
\usepackage{tabularx}
\usepackage{makecell}
\usepackage{graphicx}
\usepackage{microtype}
\usepackage{xcolor}
\usepackage{hyperref}
\usepackage{xurl}
\newcolumntype{L}{>{\raggedright\arraybackslash}X}
\newcolumntype{Y}{>{\centering\arraybackslash}X}

\hypersetup{
  pdftitle={Disentangling Answer Correctness and Evidence Provenance in Retrieval-Augmented Generation for Engineering Standards},
  pdfauthor={Qingchuan Zhu; Shuyue Tong; Pengju Ren},
  colorlinks=true,
  linkcolor=blue,
  citecolor=blue,
  urlcolor=blue
}

\title{Disentangling Answer Correctness and Evidence Provenance in Retrieval-Augmented Generation for Engineering Standards}
\author{Qingchuan Zhu$^{1,*}$ \and Shuyue Tong$^{1}$ \and Pengju Ren$^{2}$}
\date{}

\begin{document}
\maketitle

\begin{center}
\small
$^{1}$ Sinopec Petroleum Engineering Zhongyuan Co., Ltd., No.~33 Zhengguang North Street, Zhengdong New District, Zhengzhou, Henan, China

$^{2}$ Xi'an Jiaotong University, No.~28 Xianning West Road, Xi'an, Shaanxi 710049, P.R. China

\vspace{0.4em}
$^{*}$Corresponding author: Qingchuan Zhu \\
Email: \href{mailto:zhuqingchuan@foxmail.com}{zhuqingchuan@foxmail.com} \\
ORCID: 0000-0003-1816-070X
\end{center}

\begin{abstract}
Retrieval-Augmented Generation (RAG) systems are commonly evaluated by retrieval performance and answer correctness, but a correct answer does not imply that a model can reliably produce citations that software can verify. In a \textbf{2$\times$2 controlled experiment} with \textbf{Qwen3-14B}, we compare a base model and a domain-supervised fine-tuned (SFT) model with and without RAG. With RAG enabled, their strict answer correctness rates are \textbf{83\%} and \textbf{80\%}, respectively, while their end-to-end traceability success rates under the frozen evaluation protocol are \textbf{90\%} and \textbf{4\%}. Further analysis shows that the dominant failure in the latter configuration is not a collapse in answer quality, but unstable compliance of the historical domain-SFT configuration with the structured citation protocol, leading to missing, invalid, or deterministically unresolvable citation IDs. Motivated by this observation, we separate reliability in high-constraint RAG systems into three layers: \textbf{evidence availability, answer correctness, and provenance integrity}. We further adopt a simple deterministic provenance design in which the language model returns only an answer and local citation IDs from the current evidence package, while formal source information is resolved by software from those IDs. We provide a layered evaluation method and an accompanying synthetic reference implementation for validating local citations, deterministic provenance resolution, and representative failure modes.
\end{abstract}


\section{Introduction}

RAG systems are often summarized as a two-stage ``retrieve--generate'' pipeline: the system first obtains relevant content from an external knowledge base, and a language model then answers the question using that content. Accordingly, many evaluations focus on two questions: whether the retriever found the target information and whether the final answer is correct.

For professional systems used in industrial infrastructure design, equipment-specification review, regulatory compliance, and other settings that require audit, verification, or accountability, those two questions are insufficient. A third question is equally important:

\begin{quote}
\textbf{Can the system provide a machine-verifiable account of which evidence was actually used during inference to support the current answer?}
\end{quote}

The problem studied in this paper arose from a concrete experimental observation. In a \textbf{2$\times$2 controlled experiment} with \textbf{Qwen3-14B}, we compared a base model and a domain-supervised fine-tuned (SFT) model with and without RAG. With RAG enabled, the strict answer correctness rates of the two models were \textbf{83\%} and \textbf{80\%}, but their end-to-end traceability success rates under the frozen evaluation protocol were \textbf{90\%} and \textbf{4\%}. Further inspection showed that the main failure in the latter configuration was not a large decline in answer quality. Instead, activation of the historical domain-SFT configuration was associated with a sharp deterioration in structured citation-protocol compliance, manifested as missing, invalid, or deterministically unresolvable citation IDs.

This observation shows that ``answering correctly'' and ``providing a verifiable citation chain'' are not the same system property. A retriever may successfully surface the correct evidence, and the generator may still produce a correct answer, yet software cannot establish a deterministic provenance chain if the citation format breaks, evidence identity is lost, or formal source strings are freely generated by the model. Conversely, a structurally valid citation does not imply that the cited evidence actually supports the answer.

We therefore decompose reliability in high-constraint RAG systems into three related but non-equivalent layers:

\[
\text{Evidence Availability}
\neq
\text{Answer Correctness}
\neq
\text{Provenance Integrity}.
\]

\textbf{Evidence availability} asks whether sufficient relevant evidence reaches the generation stage. \textbf{Answer correctness} concerns whether the natural-language answer itself is correct. \textbf{Provenance integrity} asks whether the system can deterministically identify the evidence actually cited by the model and resolve those citations back to real source metadata. A further property, \textbf{evidence support}, asks whether the cited evidence semantically supports the answer; it is also distinct from provenance integrity.

The aim of this work is not to reinvent BM25, dense retrieval, rerankers, or other mature components. Instead, we ask how these reliability properties can be made explicit in both system architecture and evaluation. We formulate three research questions:

\textbf{RQ1:} How should a professional RAG system represent evidence availability, answer correctness, and source verifiability as separate properties?

\textbf{RQ2:} Why should answer correctness not be used as a proxy for provenance integrity?

\textbf{RQ3:} How can the generation interface be designed so that the language model performs semantic selection without being responsible for generating formal source identity?

The main contributions are:

\begin{enumerate}
\item \textbf{Empirical observation.} In a Qwen3-14B 2$\times$2 controlled experiment, we observe similar strict answer correctness under RAG (83\% vs.\ 80\%) but a large separation in end-to-end traceability under the frozen evaluation protocol (90\% vs.\ 4\%), with the dominant difference located in structured citation-protocol compliance.
\item \textbf{Three-layer reliability framework.} We treat evidence availability, answer correctness, and provenance integrity as distinct system properties, while reserving evidence support for a separate semantic evaluation.
\item \textbf{Deterministic provenance boundary.} The model returns only local citation IDs from the current evidence package, while formal source identity is recovered by software.
\item \textbf{Layered evaluation and public reference implementation.} We separately evaluate retrieval, answer quality, structured output, citation validity, provenance resolution, and evidence support, and provide an original synthetic reference implementation that demonstrates the mechanism and representative failure modes.
\end{enumerate}

The framework was motivated by question answering over industrial engineering design standards, where documents are long, clause hierarchies are explicit, constraints are dense, and answers often need to be traced back to their original basis by engineers. The framework is not tied to a single industry, however. The same design principle applies whenever answers must be traceable to auditable sources, including regulations, policies, manuals, procedures, and other high-constraint knowledge bases.

\section{Related Work}

\subsection{Retrieval-Augmented Generation and Adaptive Evidence Use}

RAG combines parametric language models with external non-parametric knowledge so that models can access updatable information at generation time. Lewis et al.\ introduced the RAG framework by coupling neural retrieval with generation and demonstrated the value of external retrieval memory on knowledge-intensive NLP tasks \cite{ref1}. Later surveys describe RAG as a system paradigm comprising retrieval, augmentation, and generation modules, emphasizing its benefits for knowledge updating, interpretability, and avoiding the need to encode all knowledge into model parameters \cite{ref2}.

Subsequent work has investigated when to retrieve, what to retrieve, and how to use retrieved material. Self-RAG uses reflection tokens to learn adaptive retrieval and self-evaluation, illustrating that injecting a fixed amount of retrieved context into every query is not the only design choice \cite{ref10}. Together, these studies show that RAG performance depends not only on the generator but also on retrieval quality, evidence selection, and the model's use of evidence during generation.

Our work shares the view that external knowledge should be treated as explicit generation-time evidence. The difference is that we focus on whether \emph{evidence identity remains machine-verifiable after generation}, rather than treating citations as unrestricted free text.

\subsection{Long Documents and Structure-Aware Retrieval}

Engineering standards are typically long documents with explicit sections, clauses, tables, equations, and appendices. Fixed-length chunking is simple, but it can separate conditions from conclusions and break natural context boundaries. RAPTOR addresses context fragmentation by recursively clustering and summarizing text into a multilevel tree, allowing retrieval at different abstraction levels \cite{ref8}. TreeRAG further preserves hierarchical relationships through tree-structured storage and bidirectional traversal and reports benefits on long financial, legal, and medical documents \cite{ref12}. More recent discourse-aware hierarchical retrieval likewise suggests that natural document structure can improve evidence localization for long-document question answering \cite{ref13}.

We do not propose a new hierarchical retrieval algorithm. Instead, we adopt a more general requirement: knowledge units should preserve natural section, clause, table, or other document boundaries where possible and retain stable source metadata. This allows retrieved content to support generation while also remaining available for downstream provenance resolution.

\subsection{Sparse Retrieval, Dense Retrieval, and Reranking}

BM25 remains a strong text-retrieval baseline whose probabilistic relevance framework effectively exploits term frequency and document-length signals \cite{ref3}. Dense Passage Retrieval (DPR) demonstrated the value of dense neural representations for semantic retrieval \cite{ref4}. These signals are naturally complementary in technical standards: specialized terminology, identifiers, numeric values, and fixed phrases favor lexical matching, while natural-language paraphrases benefit from semantic matching.

Reciprocal Rank Fusion (RRF) provides a training-free way to combine multiple ranked lists \cite{ref5}, while cross-encoder rerankers can jointly encode query--passage pairs to improve candidate ordering \cite{ref6}. The three-layer reliability framework proposed here is not tied to a particular retriever. BM25, dense, hybrid, and hierarchical retrieval can all serve the first layer as long as the system explicitly records which evidence actually reaches the downstream generation stage.

\subsection{Citation Generation, Evidence Support, and RAG Evaluation}

Providing retrieved content to a model does not automatically make its answer verifiable. ALCE separates answer quality from citation quality in long-form generation and explicitly evaluates whether citations support generated content \cite{ref7}. RAGChecker further proposes a fine-grained modular diagnostic framework that separately evaluates retriever and generator behavior, helping localize failure points in end-to-end RAG systems \cite{ref11}.

In databases and information systems, provenance has long been used to describe where data comes from and how it is derived. Buneman et al.\ systematically distinguished why-provenance from where-provenance \cite{ref17}, while the W3C PROV model provides a general framework for describing entities, activities, agents, and derivation relationships \cite{ref18}. We do not claim to redefine provenance. Rather, we apply the principle that source identity should be preserved and resolved by the system to the RAG generation interface: the model selects local references from the current evidence package, and software recovers formal source identity.

Following this layered perspective, we make \textbf{machine-resolvable provenance} an explicit system layer. The generator returns only the answer and local citation IDs from the current evidence package; document name, page, clause, and knowledge-unit identity are mapped deterministically by software. We therefore distinguish retrieval, evidence sufficiency, answer correctness, structured citation, provenance resolution, and evidence support rather than compressing them into a single ``RAG accuracy'' score.

\subsection{Regulatory and Technical-Document Question Answering}

Compared with open-domain question answering, legal, regulatory, and technical standards place greater emphasis on precise evidence localization and reviewable citations. LegalBench-RAG evaluates retrieval as a distinct component of legal RAG and emphasizes retrieving precise, minimal relevant text spans from long legal documents rather than only returning document-level results \cite{ref14}. In regulatory question answering, work from RegNLP 2025 explicitly separates regulatory retrieval from answer generation and uses retrieval, reranking, and generation as a pipeline for compliance-oriented questions \cite{ref15}.

Recent work on technical documents also emphasizes structural relationships. TechDocRAG targets technical standards, user manuals, and engineering documents and incorporates relationships among clauses, tables, diagrams, and procedural steps into retrieval representations \cite{ref16}. These studies show that identifying the relevant portion of a high-constraint long document is itself a distinct evaluation problem. We go one step further and ask whether source identity remains resolvable and verifiable after the evidence has entered the generation stage.

\subsection{Domain Fine-Tuning and Runtime Retrieval}

Professional systems face another design choice: whether to encode domain knowledge in model parameters or provide external knowledge at inference time through RAG. Ovadia et al.\ compare unsupervised fine-tuning with RAG for knowledge injection and report distinct behavior across knowledge-intensive tasks \cite{ref9}.

We do not treat ``fine-tuning versus RAG'' as an exclusive choice. Parameter adaptation and runtime evidence access can both affect the answer layer, and they can also alter structured-output and citation behavior. A more useful evaluation question is therefore: \textbf{which reliability layer does a particular model intervention improve, and does it degrade another layer?}

Overall, prior work has advanced RAG, structure-aware retrieval for long documents, hybrid retrieval, regulatory and technical-document question answering, citation evaluation, and model knowledge injection. Our contribution is not a new algorithm for any of these mature components. Instead, we focus on a system-level gap not captured by a single metric: \textbf{retrieving evidence, generating a correct answer, and establishing machine-verifiable provenance are not the same capability.}

\section{Three-Layer Reliability Framework and System Design}

The central concern is not how to make a model ``sound more like an expert,'' but how to answer three questions that professional reviewers will ask in a real audit workflow: Did the system obtain the relevant basis? Is the answer itself correct? Can the answer be traced back to a verifiable source?

\subsection{Three Reliability Layers}

\textbf{Evidence availability} asks whether the system delivers sufficient relevant evidence to the generator. It is mainly affected by knowledge-unit design, retrieval, fusion, reranking, and evidence selection.

\textbf{Answer correctness} asks whether the model produces an answer that is correct, complete, and consistent with the task constraints under the given input. It is affected by evidence quality, model capability, prompting, and model adaptation.

\textbf{Provenance integrity} asks whether the system can deterministically identify the evidence actually cited by the model and resolve those citations back to real sources. This requires citation IDs to belong to the current evidence package and to map to stable source metadata. Once provenance is resolved, the system can separately evaluate whether the cited evidence actually supports the answer.

The three layers are sequentially related but are not logically equivalent.

\begin{figure}[htbp]
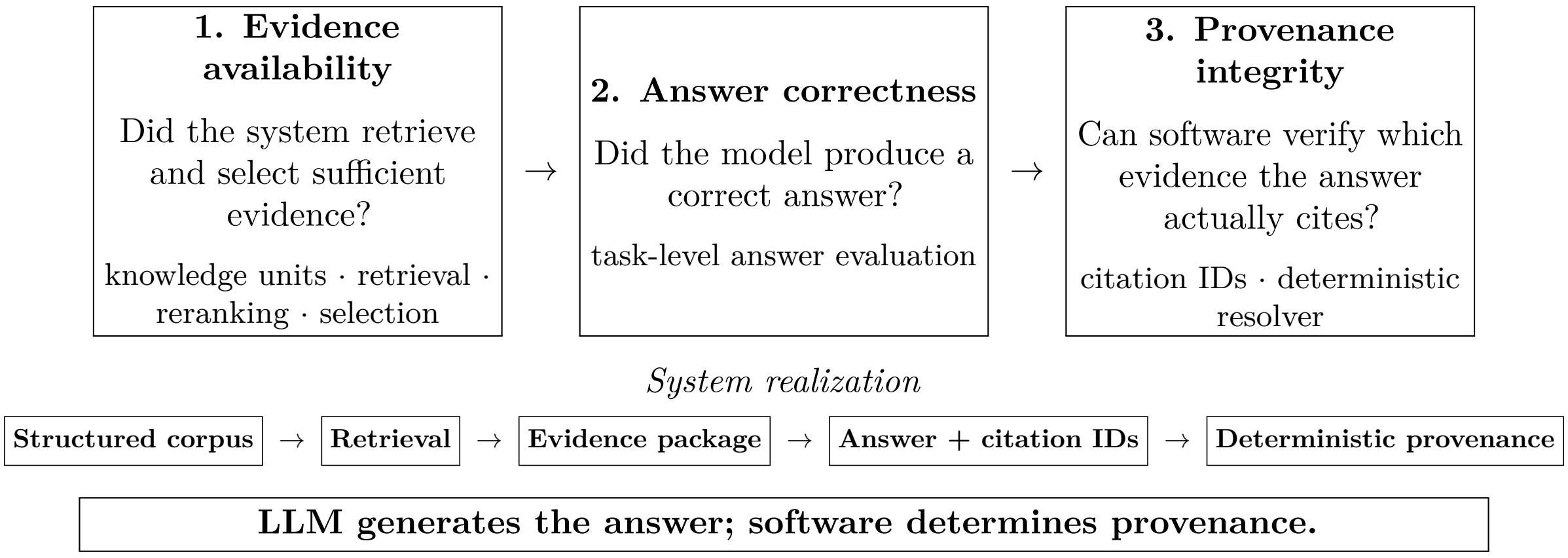

\centering
\small
\setlength{\tabcolsep}{3pt}
\renewcommand{\arraystretch}{1.15}
\begin{tabular}{c c c c c}
\fbox{\parbox[c][3.1cm][c]{0.245\textwidth}{\centering\textbf{1. Evidence availability}\\[0.6em]
Did the system retrieve and select sufficient evidence?\\[0.6em]
\footnotesize knowledge units $\cdot$ retrieval $\cdot$ reranking $\cdot$ selection}}
& $\rightarrow$ &
\fbox{\parbox[c][3.1cm][c]{0.245\textwidth}{\centering\textbf{2. Answer correctness}\\[0.6em]
Did the model produce a correct answer?\\[0.6em]
\footnotesize task-level answer evaluation}}
& $\rightarrow$ &
\fbox{\parbox[c][3.1cm][c]{0.245\textwidth}{\centering\textbf{3. Provenance integrity}\\[0.6em]
Can software verify which evidence the answer actually cites?\\[0.6em]
\footnotesize citation IDs $\cdot$ deterministic resolver}}
\end{tabular}

\vspace{0.8em}
\textit{System realization}

\vspace{0.4em}
\resizebox{\textwidth}{!}{%
\begin{tabular}{c c c c c c c c c}
\fbox{\strut\textbf{Structured corpus}} & $\rightarrow$ &
\fbox{\strut\textbf{Retrieval}} & $\rightarrow$ &
\fbox{\strut\textbf{Evidence package}} & $\rightarrow$ &
\fbox{\strut\textbf{Answer + citation IDs}} & $\rightarrow$ &
\fbox{\strut\textbf{Deterministic provenance}}
\end{tabular}}

\vspace{0.8em}
\fbox{\parbox{0.88\textwidth}{\centering\textbf{LLM generates the answer; software determines provenance.}}}

\caption{Three reliability layers and their realization in an evidence-traceable RAG system. The layers are sequentially related, but success at one layer does not imply success at the next. Evidence support is a semantic evaluation performed after provenance resolution and is not equivalent to provenance integrity.}
\label{fig:three-layer-framework}
\end{figure}

\subsection{Evidence Package}

Given a question \(q\) and a knowledge base \(\mathcal{D}\), the system first forms a candidate set and then selects the evidence package supplied to generation:

\[
R_q=\mathrm{Retrieve}(q,\mathcal{D}), \qquad
E_q=\mathrm{Select}(q,R_q).
\]

Each item in the evidence package receives a \textbf{local citation ID}, such as \texttt{E1} or \texttt{E2}. The local ID is valid only within the current question's evidence package and is bound to stable knowledge-unit metadata:

\begin{verbatim}
{
  "E1": {
    "unit_id": "u-001",
    "text": "...",
    "metadata": {
      "document_id": "doc-a",
      "page": 4,
      "clause": "2.1"
    }
  }
}
\end{verbatim}

This design separates the short reference token shown to the model from the formal source identity maintained internally by the system.

\subsection{Generation Contract}

The generator returns a minimal structured object:

\begin{verbatim}
{
  "answer": "...",
  "citation_ids": ["E1", "E3"]
}
\end{verbatim}

The model may decide which local IDs from the current evidence package should be cited, but it is not responsible for regenerating formal document names, page numbers, or clause identifiers. This reduces the risk that semantically correct content is paired with source strings that have been regenerated or fabricated by the language model.

The generator may be a real LLM or a deterministic mock generator used for testing. The public reference implementation does not require an API key by default, allowing the provenance mechanism itself to be tested independently of any hosted model.

\subsection{Deterministic Provenance Resolution}

After the structured output yields a citation set \(C\), software computes

\[
P=\mathrm{Resolve}(C,E_q,M),
\]

where \(M\) denotes knowledge-unit metadata and \(P\) denotes the resolved provenance.

The resolver follows a simple but important rule:

\begin{quote}
\textbf{Only citation IDs that actually exist in the current evidence package may enter formal provenance.}
\end{quote}

If the model returns \texttt{E999} when no such ID exists in the current package, that citation is marked invalid. The system must not infer, from model-generated text, which source the model may have intended to cite.

\subsection{Layered Evaluation}

We recommend reporting at least the following indicators separately:

\begin{itemize}
\item \textbf{retrieval hit / evidence availability}: whether relevant evidence was retrieved and selected;
\item \textbf{answer correctness}: whether the answer is correct;
\item \textbf{structured-output validity}: whether the output satisfies the required schema;
\item \textbf{citation validity}: whether citation IDs belong to the current evidence package;
\item \textbf{provenance resolved}: whether valid citations are deterministically resolved to sources;
\item \textbf{evidence support}: whether the evidence actually cited supports the answer.
\end{itemize}

\textbf{Provenance integrity} answers only whether citation identity is real, valid, and deterministically resolvable by software. \textbf{Evidence support} goes further and asks whether the resolved evidence semantically supports the answer. The latter may be evaluated by humans, rules, or a separate judge and should not be merged with answer correctness or provenance resolution.

To avoid terminological ambiguity, we define \textbf{end-to-end traceability success under the frozen evaluation protocol} as

\[
T_{\mathrm{e2e}}
=
\mathrm{StructuredValid}
\land
\mathrm{ProvenanceIntegrity}
\land
\mathrm{EvidenceSupport}.
\]

This composite metric contains both deterministic provenance checks and semantic support evaluation. We therefore do not call the entire composite metric ``machine-verifiable.'' In this paper, \textbf{machine-verifiable} is reserved for provenance integrity: whether a citation ID is valid, whether it belongs to the current evidence package, and whether software can deterministically resolve it to a source.

In the accompanying synthetic reference implementation, \texttt{supporting\_units\_cited} checks only whether the gold supporting units are covered by resolved citations so that the default tests remain fully deterministic and require no external judge. It is a \textbf{supporting-unit coverage proxy}, not semantic entailment. Semantic evidence support in a real system still requires a human, a rule-based evaluator, or a separate semantic evaluator.

\section{Reference Implementation}

\subsection{Clean-Room Implementation}

The accompanying reference implementation uses entirely synthetic engineering documents and was prepared under a clean-room release boundary. It retains the software boundaries most relevant to real engineering-standard question answering---evidence packages, local citation IDs, and deterministic source resolution---without reproducing any specific engineering project. It is not a public mirror of an internal system and contains no real technical standards, internal benchmark, per-question records from the real experiment, model weights, or historical domain-adaptation assets. The public version passed clean-history, full-history, and fresh-clone reproducibility checks and was released with an independent Git history.

The reference implementation retains only the generic mechanism:

\begin{verbatim}
Synthetic document
-> knowledge units
-> retrieval
-> evidence package
-> answer + local citation IDs
-> deterministic provenance
-> layered evaluation
\end{verbatim}

All rules, sections, and numerical values in the synthetic corpus are original fictional content and are not paraphrased from any real technical standard.

\subsection{Replaceable Components}

The framework intentionally places specific models and retrieval algorithms behind interfaces. The reference implementation can use simple BM25 or another lightweight retriever; the generation side uses a mock generator by default while allowing users to connect their own LLM.

The core contribution therefore does not depend on a particular embedding model, reranker, or generation model. The stable requirements are:

\begin{enumerate}
\item the evidence package has an explicit boundary;
\item citation IDs are local and verifiable;
\item provenance is recovered only from system-owned metadata;
\item each reliability layer is evaluated separately.
\end{enumerate}

\subsection{Why Use a Synthetic Corpus}

The public implementation uses a synthetic corpus for two reasons.

First, it allows readers to validate the provenance mechanism without obtaining copyrighted professional standards.

Second, it separates \emph{mechanism correctness} from \emph{benchmark performance on a specific industrial domain}. The former can be fully public and automatically tested. The latter belongs to application-specific research and must be handled according to the relevant data-rights and confidentiality constraints.

In particular, \texttt{supporting\_units\_cited} in the synthetic implementation indicates only whether resolved citations cover the gold supporting units annotated for the synthetic question. This metric supports deterministic testing of the support chain, but it does not claim to solve general semantic evidence support.

\section{Qwen3-14B 2$\times$2 Controlled Experiment}

\subsection{Experimental Design and Frozen Protocol}

To separate the effects of runtime evidence access from domain model adaptation, we constructed a \textbf{2$\times$2 controlled experiment} on the same question set. The base model belongs to the Qwen3-14B family \cite{ref19}; the formal run used \texttt{unsloth/Qwen3-14B-unsloth-bnb-4bit} at the fixed revision
\path{46105e245750aad3be7fd1d81c21cb03a0e438ed}.
The historical domain adaptation used LoRA/SFT with 1,629 training examples in total: 1,466 for training and 163 for validation, over three epochs. The LoRA rank was 16, alpha was 32, and target modules included the q, k, v, o, gate, up, and down projections.

The two experimental factors were:

\begin{itemize}
\item \textbf{Model adaptation}: Base / historical domain SFT;
\item \textbf{Runtime evidence}: NoRAG / RAG.
\end{itemize}

This yields four configurations:

\begin{table}[htbp]
\centering
\caption{Experimental configurations.}
\label{tab:configs}
\small
\begin{tabularx}{0.82\textwidth}{@{}lYY@{}}
\toprule
Configuration & Model & Runtime evidence \\
\midrule
A & Base & NoRAG \\
B & Historical domain SFT & NoRAG \\
C & Base & RAG \\
D & Historical domain SFT & RAG \\
\bottomrule
\end{tabularx}
\end{table}

The experiment used the same set of \textbf{100 questions}, evenly distributed across four categories: \texttt{condition\_limit}, \texttt{definition\_classification}, \texttt{fact\_regulation}, and \texttt{formula\_calculation}, with 25 questions per category. Before the formal run, the candidate test set was checked against the historical SFT training data for leakage. Two overlapping questions were identified and replaced. After replacement, the exact, normalized, high lexical-overlap, and near-match checks all returned zero.

All four configurations used the same answer-evaluation criteria. Configurations C and D used, question by question, the same frozen retrieval process, the same evidence package, the same prompt construction, and the same structured-output requirements. Their divergence therefore occurred after the evidence had already entered the generation stage. The formal experiment produced 400 responses, 100 for each of A/B/C/D, with zero runtime failures. After the primary results were generated, they were not overwritten by parser modifications, regeneration, or re-judging. The later structured-output analysis was conducted only as a post-hoc analysis to explain the frozen results.

Answer quality was assigned one of four labels under the frozen semantic evaluation protocol: \texttt{CORRECT}, \texttt{MOSTLY\_CORRECT}, \texttt{PARTIALLY\_CORRECT}, and \texttt{INCORRECT}. We use the proportion labeled \texttt{CORRECT} as \textbf{strict answer correctness}. For the RAG configurations, we additionally measure structured-output validity, provenance integrity, and \textbf{end-to-end traceability success under the frozen evaluation protocol}. The latter requires valid structured output, citation IDs that can be deterministically resolved from the current evidence package, and cited evidence that passes the support evaluation.

\subsection{Answer Correctness}

Table~\ref{tab:accuracy} reports strict answer correctness for all four configurations.

\begin{table}[htbp]
\centering
\caption{Strict answer correctness in the Base/SFT $\times$ NoRAG/RAG 2$\times$2 experiment.}
\label{tab:accuracy}
\small
\begin{tabularx}{0.78\textwidth}{@{}LY@{}}
\toprule
Configuration & \makecell{Strict answer\\correctness} \\
\midrule
A: Base + NoRAG & 7\% \\
B: SFT + NoRAG & 9\% \\
C: Base + RAG & \textbf{83\%} \\
D: SFT + RAG & \textbf{80\%} \\
\bottomrule
\end{tabularx}
\end{table}

In this experiment, runtime retrieval provided the dominant improvement in answer correctness: the Base model increased from 7\% to 83\%, while the SFT model increased from 9\% to 80\%. By comparison, the historical SFT changed the NoRAG result by +2 percentage points; under RAG, C and D differed by only -3 percentage points.

The paired results also do not support interpreting this 3-point difference as a clear negative effect of SFT. In the paired C/D comparison, D outperformed C on 4 questions, the two tied on 89 questions, and C outperformed D on 7 questions. The 2$\times$2 interaction was -5 percentage points, with an approximate bootstrap interval of [-14, +4] percentage points, which includes zero. We therefore make only the following limited interpretation: \textbf{under the present experimental setting, no clear additional strict-accuracy gain from the historical domain SFT was observed once RAG was already enabled.}

These results do not imply that ``SFT is generally ineffective'' or that ``RAG is always superior to fine-tuning.'' They describe only the behavior observed under the current model, training data, and evaluation protocol.

\subsection{Separation Between Answer Correctness and Provenance/Traceability}

Configurations C and D had similar answer correctness, but their machine-verifiable provenance integrity differed sharply.

\begin{table}[htbp]
\centering
\caption{Answer correctness, provenance integrity, and end-to-end traceability for the two RAG configurations.}
\label{tab:traceability}
\small
\setlength{\tabcolsep}{4pt}
\begin{tabularx}{\textwidth}{@{}L Y Y Y@{}}
\toprule
Configuration &
\makecell{Strict answer\\correctness} &
\makecell{Provenance\\integrity} &
\makecell{End-to-end\\traceability success} \\
\midrule
C: Base + RAG & \textbf{83\%} & \textbf{93\%} & \textbf{90\%} \\
D: SFT + RAG & \textbf{80\%} & \textbf{4\%} & \textbf{4\%} \\
\bottomrule
\end{tabularx}
\end{table}

Under C, 93 of 100 responses satisfied the structured-citation and deterministic provenance-resolution requirements. Those 93 samples entered semantic support evaluation, and 90 were judged \texttt{SUPPORTED}. Under D, only 4 of 100 responses formed a valid structured provenance chain. Only those four therefore entered support evaluation, and all four were judged \texttt{SUPPORTED}. The other 96 D samples terminated before semantic support evaluation because they lacked a machine-resolvable citation chain.

Two layers must be distinguished here. \textbf{Provenance integrity} is machine-verifiable: software can determine whether a citation ID belongs to the current evidence package and can resolve a valid ID to source metadata owned by the system. \textbf{End-to-end traceability success}, by contrast, also includes semantic evidence support. It is therefore a composite measure under the frozen evaluation protocol rather than a purely deterministic software property.

Accordingly, D's 4\% does \emph{not} mean that only 4\% of its answers were semantically supportable by evidence. It means that, under the frozen structured-citation protocol, only 4\% of outputs formed a complete, machine-resolvable evidence chain that subsequently passed support evaluation.

\subsection{Post-Hoc Failure Analysis: Where Did the Failure Occur?}

Post-hoc inspection of the frozen outputs indicates that the dominant problem in D occurred at the \textbf{generation interface}, not at retrieval. C and D received the same evidence package for each paired question, but D often stopped returning the required JSON object and local citation IDs. Instead, it produced natural-language source descriptions, clause-style references, free-text citations, or omitted the citation field entirely.

More specifically, in Base + RAG, 100/100 outputs began as JSON objects and 93/100 passed the frozen structured parser. In SFT + RAG, 0/100 outputs began as JSON objects. Only six outputs contained an embedded JSON object, and only four of those satisfied the frozen \texttt{answer + citation\_ids} contract.

Among the 96 provenance-failure samples in D, \textbf{76 answers were still labeled CORRECT, 16 MOSTLY\_CORRECT, 3 PARTIALLY\_CORRECT, and 1 INCORRECT}. Thus, 92 of the 96 provenance failures retained at least relatively high semantic answer quality. The post-hoc result illustrates

\[
\text{Answer Correctness} \not\Rightarrow \text{Provenance Integrity}.
\]

More cautiously, \textbf{in this experiment, activation of the historical domain LoRA/SFT was associated with a substantial decline in structured-output protocol compliance}. We do not generalize this result into claims that ``SFT breaks JSON output'' or that ``domain fine-tuning reduces traceability.'' Rather, the result demonstrates that model adaptation can change interface behavior on which a software system depends, and that such behavior should be tested independently.

\subsection{Implications for Evaluation Design}

The experiment supports two direct conclusions.

First, \textbf{answer correctness cannot serve as a proxy for provenance or end-to-end traceability}. A strict correctness rate of 80\% can coexist with 4\% provenance integrity and 4\% end-to-end traceability.

Second, \textbf{provenance integrity must also be separated from evidence support}. Under C, provenance integrity was 93\%, whereas end-to-end traceability was 90\%, meaning that three samples had valid and resolvable citation identities but did not pass the support evaluation.

A high-constraint RAG system should therefore observe answer quality, structured output, citation validity, provenance resolution, and evidence support separately rather than reducing system reliability to a single aggregate accuracy.

\section{Failure-Mode Demonstration}

This section does not treat the synthetic demonstration as an industrial performance benchmark. Instead, it uses synthetic cases to show that the three-layer framework distinguishes different failure modes.

\begin{table}[htbp]
\centering
\caption{Representative combinations across the reliability layers.}
\label{tab:failure-modes}
\footnotesize
\setlength{\tabcolsep}{3pt}
\begin{tabularx}{\textwidth}{@{}c
>{\centering\arraybackslash}p{0.12\textwidth}
>{\centering\arraybackslash}p{0.11\textwidth}
>{\centering\arraybackslash}p{0.10\textwidth}
>{\centering\arraybackslash}p{0.14\textwidth}
L@{}}
\toprule
Case &
\makecell{Evidence\\available} &
\makecell{Answer\\correct} &
\makecell{Citation\\valid} &
\makecell{Evidence supports\\answer} &
Interpretation \\
\midrule
A & Yes & Yes & Yes & Yes & Ideal traceable answer \\
B & Yes & Yes & No & -- & Answer is correct, but provenance fails \\
C & Yes & No & Yes & No & Provenance is valid, but the answer is wrong \\
D & No & Yes & -- & -- & Correct by chance; grounding is not established \\
E & Yes & Yes & Yes & No & Citation is valid, but the evidence does not support the conclusion \\
\bottomrule
\end{tabularx}
\end{table}

These combinations show why a single ``RAG accuracy'' score cannot adequately describe system state.

\subsection{Correct Answer, Failed Provenance}

Suppose the retriever has already placed the correct evidence in the evidence package and the model generates the correct answer, but it returns a citation ID that does not exist. To a human reader, the answer may appear entirely reasonable. To an audit system, however, the provenance chain should fail.

Therefore,

\[
\text{Answer Correct} \not\Rightarrow \text{Provenance Valid}.
\]

\subsection{Valid Provenance, Incorrect Answer}

The reverse also holds. A model may correctly cite \texttt{E1}, and the resolver may correctly map it back to the real source, yet the model can still reason incorrectly over that evidence. In this case provenance is intact and the failure occurs at the answer layer.

Therefore,

\[
\text{Provenance Valid} \not\Rightarrow \text{Answer Correct}.
\]

\subsection{Valid Citation Does Not Imply Evidence Support}

A valid citation ID proves only that the cited object exists and can be resolved. It does not prove that the object supports the current conclusion. Evidence support therefore requires a separate evaluation.

This distinction matters because formatting and source identity are software-integrity properties, while support is a semantic relationship.

\section{Implications for Professional RAG Evaluation}

\subsection{A Single End-to-End Accuracy Obscures Failure Location}

A professional RAG system can fail at least at six points:

\begin{verbatim}
Retrieval
-> Evidence sufficiency
-> Answer quality
-> Structured output
-> Provenance
-> Evidence support
\end{verbatim}

If only one final accuracy score is retained, the system cannot distinguish between ``the evidence was never retrieved'' and ``the evidence was retrieved but used incorrectly.'' These are fundamentally different failures.

The primary value of layered evaluation is therefore diagnostic, not merely the production of more metrics.

\subsection{Provenance Should Not Be Model-Generated Auxiliary Text}

Allowing a language model to directly generate ``document name + page + clause + quoted text'' may appear natural, but it places source integrity back into probabilistic generation.

We adopt the opposite boundary: the model makes a local semantic selection within a bounded evidence package, while formal source information is recovered by deterministic software.

From a software-architecture perspective, this assigns

\begin{itemize}
\item \textbf{semantic reasoning} to the language model;
\item \textbf{identity and data integrity} to deterministic software.
\end{itemize}

This is closer to the design logic of database primary keys, object references, and tool-call schemas.

\subsection{Model Adaptation Can Change Interface Behavior}

The results in Section~5 show that, in the present experiment, activation of the historical domain LoRA/SFT was associated with a large change in structured-output and citation behavior while answer correctness remained at a similar level. The relevant question is not whether the adapted model is ``smarter,'' but whether it still obeys the interface contract on which the surrounding software depends.

Any model replacement or domain adaptation should therefore re-test at least

\begin{itemize}
\item answer correctness;
\item structured-output validity;
\item citation validity;
\item provenance resolution.
\end{itemize}

For high-constraint systems, ``can answer the question'' and ``can function as a stable software component'' are distinct evaluation objectives.

\subsection{Implications for Agents and Tool-Calling Systems}

The same issue extends beyond RAG citations. Similar boundaries arise whenever a language model must emit

\begin{itemize}
\item tool identifiers;
\item database keys;
\item object IDs;
\item workflow states;
\item citation IDs.
\end{itemize}

A more robust design principle is:

\begin{quote}
\textbf{Let the model make semantic choices among constrained candidates; let software perform final identity resolution.}
\end{quote}

The provenance framework can therefore be understood as a more general problem in LLM-system interface design.

\section{Limitations and Threats to Validity}

First, this work is primarily a systems-method and evaluation-framework paper rather than a new retrieval or generation algorithm. Its contribution should be understood as reliability decomposition, interface diagnosis, and software-boundary design rather than state-of-the-art performance from an individual component.

Second, the main Qwen3-14B experiment contains 100 questions. Although the same question set is used for paired comparisons and the historical SFT training data were checked for leakage, the evaluation remains a hundred-question professional-domain test set rather than a large expert-authored benchmark. The values 83\%, 80\%, 90\%, and 4\% should therefore be interpreted as observations from the frozen experiment, not as cross-domain population estimates.

Third, answer quality and evidence support include automated semantic evaluation and may therefore be affected by judge-model, prompting, and model-family biases. We reduce the risk of post-hoc adjustment by freezing the evaluation protocol, preserving raw outputs, and not overwriting historical results, but an automated judge is not equivalent to expert human review.

Fourth, the structured-output classification and D-group failure analysis in Section~5.4 are \textbf{post-hoc analyses}. They are used to explain the already-observed provenance divergence in the primary experiment. They were not pre-specified primary outcome measures and are not used to recalculate the frozen main results.

Fifth, a deterministic resolver can establish only that a cited object is real, valid, and identity-resolvable. It cannot by itself prove that the cited content supports the answer. Evidence support still requires human review, rule-based evaluation, or a calibrated semantic evaluator. We therefore deliberately separate provenance integrity from evidence support.

Sixth, the public reference implementation uses entirely synthetic engineering documents. The synthetic demonstration can validate the citation, provenance, and failure-mode mechanisms, but it does not represent the retrieval difficulty of real industrial corpora and cannot be used to infer accuracy in a specific professional setting.

Seventh, this paper does not prescribe a single retrieval architecture. BM25, dense retrieval, hybrid retrieval, hierarchical retrieval, and future methods can all serve the evidence-availability layer as long as the system explicitly records which evidence actually reaches generation.

Finally, the raw industrial corpus, per-question experimental records, and historical training data from the real high-constraint engineering case are not released with the preprint. We therefore treat aggregate experimental results from the real case and the synthetic reference implementation as two distinct reproducibility layers: the former reports the observed real-system phenomenon, while the latter independently validates the citation, provenance, and layered-evaluation mechanisms.

\section{Data Availability and Reproducibility}

This paper reports aggregate results from the Qwen3-14B 2$\times$2 experiment but does not release the raw standards corpus, per-question records, or domain-training data from the real industrial case. The goal of the public reproducibility package is not to replay the restricted experimental numbers, but to validate the generic software mechanisms discussed in this paper.

The accompanying synthetic reference implementation was released on \textbf{2026-09-21}:

\begin{center}
\url{https://github.com/Qingchuan-ZHU/evidence-traceable-rag}
\end{center}

The current public version is \texttt{0.1.0}. The repository uses an independent clean Git history. Source code is licensed under the Apache License 2.0, while original synthetic data, documentation, and research artifacts are licensed under CC BY 4.0. The public repository passed Python 3.11/3.12 continuous integration, the public-release audit, the Git-history audit, and fresh-clone reproducibility checks.

The public implementation uses an original synthetic corpus and provides automatically testable components for

\begin{itemize}
\item evidence-package construction;
\item generation and validation of local citation IDs;
\item structured-output validation;
\item deterministic provenance resolution;
\item an answer-correctness interface;
\item a supporting-unit coverage proxy and end-to-end traceability evaluation;
\item representative failure modes.
\end{itemize}

Within the implementation, \texttt{retrieval\_hit\_at\_k} indicates whether the retrieval stage hits a relevant knowledge unit, whereas \texttt{evidence\_available} checks whether all required evidence units actually appear in the final \texttt{EvidencePackage}. The \texttt{supporting\_units\_cited} field is only a deterministic supporting-unit coverage proxy and is not equivalent to semantic evidence support.

The public implementation contains no real engineering-standard text, private benchmark, per-question experimental records, model weights, or domain adapter. The default tests require no GPU, network connection, external API key, or downloaded language model. They can therefore independently validate the core mechanism of local citation IDs, deterministic provenance resolution, and layered evaluation.

\section{Conclusion}

This paper began with a concrete RAG anomaly: on Qwen3-14B, Base + RAG and SFT + RAG achieved strict answer correctness rates of \textbf{83\%} and \textbf{80\%}, while their end-to-end traceability rates under the frozen evaluation protocol were \textbf{90\%} and \textbf{4\%}. Further analysis showed that the main failure in the latter configuration was not a collapse in answer quality, but a large decrease in compliance with the structured citation protocol under the historical domain-SFT configuration.

The result demonstrates that

\begin{quote}
\textbf{Correct answers are not necessarily traceable answers.}
\end{quote}

To characterize this difference, we separate reliability in high-constraint RAG systems into evidence availability, answer correctness, and provenance integrity, while treating evidence support as a further independent semantic evaluation. This decomposition distinguishes failures caused by missing evidence, incorrect reasoning, broken citation identity, and citations that exist but do not support the conclusion.

At the system-design level, we adopt a simple boundary:

\begin{quote}
\textbf{The model generates the answer; software determines provenance.}
\end{quote}

The generator only needs to return local citation IDs from the current evidence package. Formal document, page, clause, and knowledge-unit identities are recovered from existing metadata by deterministic software. This does not guarantee that the answer is correct, nor does it automatically guarantee that the evidence supports the answer, but it avoids delegating source identity itself to probabilistic generation.

The accompanying synthetic reference implementation demonstrates this mechanism, the deterministic supporting-unit coverage proxy, and associated failure modes. For professional RAG systems that require audit, review, or accountability, evaluation should therefore ask more than ``Was the answer correct?'' It should separately ask whether the evidence reached generation, what the model actually cited, whether software can resolve the citations, and whether the cited evidence truly supports the answer.

\section*{Declaration of Generative AI and AI-Assisted Technologies}
\addcontentsline{toc}{section}{Declaration of Generative AI and AI-Assisted Technologies}

During the preparation of this work, Qingchuan Zhu used OpenAI ChatGPT and Codex to assist with manuscript organization, language refinement, and code and document preparation. Qingchuan Zhu reviewed and edited the resulting material and takes full responsibility for the content of the manuscript.

Generative AI models evaluated as part of the study are described separately in the Methods and are not covered by this manuscript-preparation disclosure.

\section*{Competing Interests}
\addcontentsline{toc}{section}{Competing Interests}

The authors declare no competing interests.

\end{document}